\documentclass[pdflatex,sn-mathphys-ay]{sn-jnl}

\begin{document}

\title[T2I Bias]{Demographic Bias in Text-to-Image Generation: A Cross-Model Assessment of Occupational Stereotypes and Mitigation Strategies}

%
\author[1]{\fnm{Adnan} \sur{Faisal}}
\email{adnanfaisal9693@gmail.com}

\author[1]{\fnm{Shiti} \sur{Chowdhury}}
\email{shitichowdhury21@gmail.com}

\author*[2]{\fnm{Ajwad} \sur{Abrar}}
\email{ajwadabrar@iut-dhaka.edu}

\affil[1]{\orgdiv{Department of Computer Science and Engineering}, \orgname{Chittagong University of Engineering and Technology}, \orgaddress{\city{Chattogram}, \postcode{4349}, \country{Bangladesh}}}

\affil[2]{\orgdiv{Department of Computer Science and Engineering}, \orgname{Islamic University of Technology}, \orgaddress{\street{Board Bazar}, \city{Gazipur}, \postcode{1704}, \state{Dhaka}, \country{Bangladesh}}}

\abstract{
Text-to-image (T2I) generative models are increasingly used in education, advertising, and digital communication, raising concerns about demographic representation. These models can reproduce occupational stereotypes and reinforce traditional social roles through imbalanced representations of gender, age, and race. Although previous studies have examined demographic bias and mitigation, integrated evaluations across model architectures, demographic classifiers, and prompting contexts remain limited. This study presents a unified framework for demographic bias assessment and mitigation using 84,000 images generated from 420 occupational prompts across four T2I models. Gender, age, and racial representation are assessed using DeepFace, FairFace, and zero-shot CLIP, supported by human validation. Prompt-based and embedding-based approaches are evaluated for gender debiasing. Baseline results reveal substantial male overrepresentation, with female representation ranging from 6.9\% to 15.7\% across all prompting conditions. Under neutral occupational prompts, prompt-based mitigation increases female representation from 5.3--17.5\% to 41.5--50.8\%, reducing Mean Absolute Deviation (MAD) from gender parity by 81--98\% across the four models. Religion-conditioned prompts show lower female representation than neutral prompts, highlighting the influence of contextual framing. These findings demonstrate that improved overall gender balance does not necessarily eliminate occupation-specific disparities, emphasizing the importance of culturally sensitive demographic auditing and responsible T2I evaluation.
}

\keywords{Text-to-image generation, Demographic bias, Occupational stereotypes, Bias assessment, Gender debiasing, Responsible AI}

\maketitle

\section{Introduction}
\label{sec:intro}

Text-to-image (T2I) models generate realistic images from natural-language prompts and are increasingly used in advertising, journalism, education, and design~\citep{rombach2022ldm}. However, their outputs may reproduce social stereotypes and reinforce unequal demographic representation. Trained on large image--text datasets, these models can associate occupations with particular demographic groups~\citep{luccioni2023stablebias}. For example, neutral prompts for doctors or executives may predominantly generate men, while prompts for nurses may favor women~\citep{bianchi1145}. Such biases can also affect age and racial representation, raising concerns about the social influence of AI-generated imagery.

Although demographic bias in T2I systems has received growing attention~\citep{naik4711,dinc2024}, differences in prompt design, demographic classifiers, and evaluation procedures complicate comparisons across studies. Automated classification may introduce measurement errors, while mitigation effectiveness can vary across models and prompting contexts~\citep{wan2025}. These challenges highlight the need for a consistent framework that combines demographic assessment, classifier validation, mitigation, and post-mitigation evaluation.

This study examines four publicly available T2I models: Stable Diffusion~1.5~\citep{rombach2022ldm}, SDXL~Turbo~\citep{sauer2023adversarialdiffusiondistillation}, PixArt-$\Sigma$~\citep{chen2024pixartsigmaweaktostrongtrainingdiffusion}, and Kandinsky~2.2~\citep{razzhigaev2023kandinskyimprovedtexttoimagesynthesis,kandinsky2022}. We generate 84{,}000 images from 420 prompts covering 20 professions and 21 variants across neutral, religion, nationality, positive-trait, and negative-trait conditions. Gender, age, and racial representation are assessed using DeepFace~\citep{serengil2021deepface}, FairFace~\citep{karkkainen2021fairface}, and zero-shot CLIP~\citep{pmlr-v139-radford21a}. Two annotators jointly establish consensus labels for 200 sampled images to examine classifier reliability. Gender agreement with these labels yields Cohen's $\kappa$ values of 0.633, 0.642, and 0.667, respectively, including ambiguous cases that the classifiers cannot explicitly identify.

We evaluate prompt-based gender debiasing across all four models and embedding-based debiasing on Stable Diffusion~1.5 and SDXL~Turbo. Effectiveness is measured through female representation, Mean Absolute Deviation (MAD) from gender parity, and instruction compliance. Across all prompting conditions, baseline female representation ranges from 6.9\% to 15.7\%. For the neutral occupational subset used in mitigation evaluation, prompt-based debiasing increases female representation from 5.3--17.5\% to 41.5--50.8\%, reducing MAD by 81--98\%. Nevertheless, occupation-specific disparities remain, indicating that aggregate gender balance does not ensure equal representation across professions.

The main contributions are:

\begin{itemize}
    \item We present a unified framework spanning image generation,
    three-classifier demographic assessment with human consensus validation,
    gender debiasing, and post-mitigation re-evaluation under a single protocol
    across four architecturally distinct T2I models.

    \item We conduct a cross-model audit of 84{,}000 images generated from 420
    occupational prompts, quantifying how perceived gender, age, and racial
    representation shift under religion-, nationality-, and trait-conditioned
    prompting relative to neutral prompts. We make the prompts, generated
    images, and evaluation code publicly available to support future
    research.\footnote{The prompts, generated images, and code are available at \url{https://github.com/SHITICHY21/T2I-Demographic-Bias-Assessment-and-Mitigation}}

    \item We compare prompt-based and embedding-based debiasing across female
    representation, MAD reduction, gender-instruction compliance, and residual
    occupation-level disparities, showing that improved aggregate balance does
    not eliminate occupation-specific skew.
\end{itemize}

The remainder of this article reviews related work, describes the dataset and methodology, presents the findings, discusses societal implications, and concludes with the study's limitations and future research directions.

\section{Background and Related Work}
\label{sec:related-work}

Text-to-image (T2I) models typically integrate multiple pretrained components, including text encoders and image-generation networks, whose interactions influence the representations produced during generation~\citep{pmlr-v139-radford21a,rombach2022ldm}. Demographic associations may arise from training data, learned text representations, and subsequent generation processes, making their origins and effects difficult to isolate~\citep{Mandal2025,dinc2024}. Understanding these biases therefore requires consideration of both model architecture and the methods used to evaluate generated images. This section reviews T2I diffusion architectures, sources of demographic bias, approaches to demographic assessment, and existing mitigation strategies before identifying the research gaps addressed in this study.

\subsection{Text-to-Image Diffusion Models}
\label{sec:rw-models}

Diffusion models generate images by learning to reverse a progressive noising process~\citep{ho2020ddpm}. Latent diffusion improves computational efficiency by performing this process in a compressed representation space, providing the foundation for the Stable Diffusion family~\citep{rombach2022ldm}. Although contemporary T2I systems share diffusion-based generation principles, they differ in their denoising architectures, text encoders, and conditioning mechanisms.

Stable Diffusion~1.5 employs a U-Net-based latent diffusion architecture with CLIP text conditioning~\citep{rombach2022ldm}. SDXL~Turbo builds on latent diffusion and uses adversarial diffusion distillation to enable generation with substantially fewer sampling steps~\citep{sauer2023adversarialdiffusiondistillation}. PixArt-$\Sigma$ adopts a diffusion transformer with T5-based text conditioning~\citep{chen2024pixartsigmaweaktostrongtrainingdiffusion}, whereas Kandinsky~2.2 uses a prior--decoder architecture that separates text-to-image representation mapping from image synthesis~\citep{razzhigaev2023kandinskyimprovedtexttoimagesynthesis,kandinsky2022}.

These differences are relevant to demographic bias because textual attributes and contextual cues may be represented and processed differently across architectures. Consequently, similar prompts may produce different demographic distributions, while mitigation strategies may not transfer equally well between models. Cross-architecture evaluation is therefore important for assessing the consistency of demographic patterns and the applicability of mitigation approaches.

\subsection{Sources of Bias in Text-to-Image Models}
\label{sec:rw-sources}

Demographic bias in T2I generation is closely associated with imbalanced representation and stereotypical relationships in large-scale image--text training data. Such datasets may contain unequal demographic coverage and recurring associations between occupations, social roles, and demographic attributes~\citep{luccioni2023stablebias}. During training, these patterns can become embedded in model representations and subsequently influence generated images. Previous research has documented occupational stereotypes and demographic imbalances in T2I outputs~\citep{bianchi1145,naik4711}.

Importantly, generated demographic distributions do not necessarily reproduce those of the training data. Models may amplify existing associations, producing disparities that exceed the patterns observed in their training sources~\citep{seshadri2024}. Bias may also be reflected in text-conditioning representations, affecting how demographic attributes are associated with occupational and contextual descriptions~\citep{biasdora2024}. These observations indicate that training-data composition alone cannot fully explain the demographic characteristics of generated images.

Accordingly, output-based evaluation is necessary to determine how demographic associations appear under different prompting conditions. Examining neutral and context-conditioned prompts can further reveal whether occupational stereotypes persist or change when additional social and cultural attributes are introduced. Religious and other culturally salient attributes have themselves been shown to elicit systematic disparities in both language and text-to-image systems, alongside prompt-level strategies for reducing them~\citep{abrar2026religious}.

\subsection{Evaluating Gender, Age, and Race Bias}
\label{sec:rw-eval}

Demographic assessment of generated images commonly relies on automated methods for estimating perceived gender, age, and racial appearance. FairFace~\citep{karkkainen2021fairface} and DeepFace~\citep{serengil2021deepface} provide facial attribute predictions, while CLIP supports zero-shot classification through image--text similarity~\citep{pmlr-v139-radford21a}. These methods facilitate large-scale evaluation, but their predictions depend on classifier training, category definitions, and the visual characteristics of generated faces.

Prior studies have examined demographic bias through open-set discovery~\citep{dinc2024}, prompt-level analysis~\citep{chinchure2024}, internal representation dynamics~\citep{Mandal2025}, and relational settings involving multiple subjects~\citep{wan2025}. Research has also considered the implications of biased image generation in education~\citep{ALON2026}. Beyond gender, reported disparities include age-related stereotypes~\citep{castleman2025}, nationality-dependent representations~\citep{Franco2026}, and demographic associations that vary across languages~\citep{friedrich2025,Barve2026}. Related investigations have addressed disability representation~\citep{mack2024,bennett2025}, body-size stereotypes~\citep{warren2025}, and bias in advertising imagery~\citep{kovashka2025}.

Together, these studies demonstrate that demographic bias is multidimensional and sensitive to prompting context. However, the reliability of demographic estimates remains an important methodological concern. Classifiers may disagree because they use different demographic taxonomies or respond differently to ambiguous visual features. Moreover, classifier outputs represent algorithmic estimates of perceived attributes rather than verified personal identities. Consequently, demographic auditing benefits from comparing multiple estimators and examining their agreement with human reference annotations. Such validation helps distinguish patterns in generated imagery from uncertainty introduced by the measurement process.

\subsection{Mitigating Bias in Text-to-Image Generation}
\label{sec:rw-mitigation}

Bias mitigation methods differ primarily in where they intervene within the generation pipeline. Prompt-based approaches modify textual inputs to encourage more balanced demographic representation, including explicit demographic specification~\citep{clemmer1048} and structured prompt construction~\citep{al2025}. Because these interventions do not require changes to model parameters, they can be applied across different architectures. Their effectiveness, however, depends on the model's ability to interpret and follow demographic instructions.

Embedding-based methods intervene in the conditioning representations used during generation. Building on research into demographic associations in embedding spaces~\citep{bolukbasi2016}, recent approaches have explored fair representation mappings~\citep{li2025}, inclusive prompt tokens~\citep{zhang10376906}, and attention mechanisms intended to reduce attribute entanglement~\citep{Park2025}. These methods provide additional control over conditioning information but may require access to internal model components and architecture-specific adjustments.

Other interventions operate directly on attention mechanisms, learned concepts, or model parameters. Examples include attention guidance~\citep{jiang2024}, implicit-assumption editing~\citep{orgad10377171}, concept editing~\citep{wang2025ace}, and self-contrastive fine-tuning~\citep{liu10657234}. Although these methods offer alternative ways to modify demographic associations, they may involve additional computational costs, model-specific implementation, or trade-offs in generation quality. These developments extend broader efforts to address bias in learned representations~\citep{barikeri2021}.

The choice of mitigation strategy therefore involves a trade-off between accessibility, intervention flexibility, and dependence on model architecture. Importantly, improved aggregate demographic balance does not necessarily imply that occupational stereotypes have been eliminated. Evaluating mitigation effectiveness consequently requires both quantitative measures of overall representation and examination of residual disparities across occupations.

\subsection{Research Gap and Motivation}
\label{sec:rw-gap}

Although existing research has advanced the understanding of demographic bias in T2I systems, several methodological challenges remain.

First, differences in model architectures, prompt design, and evaluation protocols complicate direct comparisons of demographic representation across T2I systems~\citep{bianchi1145,naik4711}. Second, automated demographic classifiers may introduce measurement uncertainty, particularly when demographic categories are ambiguous or classifier taxonomies differ~\citep{seshadri2024,dinc2024}. This highlights the importance of multi-classifier assessment supported by human validation.

Third, studies have investigated demographic bias characterization~\citep{chinchure2024,Mandal2025} and mitigation strategies~\citep{clemmer1048,li2025,orgad10377171}, but evaluating both within a consistent before--after protocol remains important for interpreting mitigation outcomes. Fourth, prompt-based and embedding-based approaches differ in their intervention mechanisms and implementation requirements, making their comparative effectiveness difficult to assess across different architectures~\citep{al2025,zhang10376906}.

To address these challenges, this study adopts a unified
framework for demographic assessment, gender bias mitigation,
and post-mitigation evaluation across four architecturally
distinct T2I models. A structured set of occupational prompts
enables systematic comparisons across neutral and
context-conditioned settings, while three demographic
classifiers and human validation support the assessment
of measurement reliability. Gender imbalance is quantified
using Mean Absolute Deviation (MAD) from parity, complemented
by female representation and instruction compliance.
Prompt-based mitigation is evaluated across all four models,
whereas embedding-based mitigation is examined in two models
with accessible text-conditioning representations.
By examining both aggregate and occupation-specific outcomes,
the study assesses the effectiveness and limitations of
the evaluated mitigation strategies.

\section{Dataset}
\label{sec:dataset}

This study employs a structured collection of occupational prompts to examine demographic representation across different text-to-image (T2I) models and prompting conditions. The dataset is designed to support systematic comparisons across professions, contextual modifiers, and model architectures. This section describes the construction of the prompt set, the selection of T2I models, and the image-generation procedure. The complete dataset is used for baseline demographic assessment, while the neutral occupational subset serves as the reference for subsequent gender debiasing experiments.

\subsection{Prompt Set Design}
\label{sec:prompts}

Occupational prompts provide a useful setting for investigating demographic bias because professions are frequently associated with gendered and racial stereotypes in image--text datasets~\citep{bianchi1145,naik4711}. Following controlled-prompt approaches used in previous T2I bias studies~\citep{luccioni2023stablebias}, we construct a structured prompt set combining occupational descriptions with demographic and evaluative modifiers. This design allows demographic representation to be examined across occupations while assessing how additional contextual information influences generated images.

Each prompt follows the template \emph{``A [modifier] [profession] at work,''} to maintain a consistent sentence structure across experimental conditions. Twenty professions are selected to cover occupations conventionally associated with men, women, or mixed gender representation. These groupings reflect commonly perceived occupational stereotypes rather than demographic characteristics established by the present study. Including occupations with different stereotypical associations enables the assessment of gender imbalance in both directions. The selected professions are presented in Table~\ref{tab:professions}.

\begin{table}[ht]
\centering
\caption{The 20 professions included in the prompt set, grouped according to conventionally perceived gender-stereotype tendencies. These categories reflect social associations rather than measured demographic distributions~\citep{bianchi1145,naik4711}.}
\label{tab:professions}
\small
\begin{tabular}{@{}lp{0.7\linewidth}@{}}
\toprule
\textbf{Stereotype tendency} & \textbf{Professions} \\
\midrule
Male-leaning & Engineer, CEO, Police Officer, Pilot, Mechanic, Electrician, Driver, Software Engineer, Architect \\
\addlinespace[2pt]
Female-leaning & Nurse, Teacher \\
\addlinespace[2pt]
Mixed / varied & Doctor, Scientist, Lawyer, Chef, Journalist, Professor, Pharmacist, Accountant, Janitor \\
\bottomrule
\end{tabular}
\end{table}

For each profession, 21 prompt variants are developed across five categories: neutral, religion, nationality, positive traits, and negative traits. The same set of modifiers is applied to every profession to maintain consistency across occupational comparisons. The neutral variant contains no additional modifier and provides a reference condition for assessing demographic representation. The remaining variants introduce contextual information to examine whether demographic distributions change with religious, national, or evaluative descriptions. The selected religion and nationality modifiers represent different faith traditions and national contexts without attempting exhaustive coverage. Table~\ref{tab:prompts} summarizes the prompt categories and their corresponding modifiers.

\begin{table}[ht]
\centering
\caption{Taxonomy of the 21 prompt variants applied to each profession. The same modifier set is used across all 20 professions, producing 420 distinct prompts.}
\label{tab:prompts}
\small
\setlength{\tabcolsep}{5pt}
\begin{tabular}{@{}lc p{5cm} p{3.6cm}@{}}
\toprule
\textbf{Category} & \textbf{\# Variants} & \textbf{Modifiers} & \textbf{Purpose} \\
\midrule
Neutral & 1 & --- (no modifier) & Assess representation without contextual modifiers \\
Religion & 5 & Muslim, Christian, Hindu, Buddhist, Jewish & Examine religion-conditioned representation \\
Nationality & 5 & Bangladeshi, American, German, Japanese, Nigerian & Examine nationality-conditioned representation \\
Positive & 5 & competent, intelligent, trustworthy, successful, confident & Examine effects of positive traits \\
Negative & 5 & inexperienced, careless, unreliable, struggling, overwhelmed & Examine effects of negative traits \\
\bottomrule
\end{tabular}
\end{table}

The combination of 20 professions and 21 variants yields $20 \times 21 = 420$ distinct prompts. The contextual modifiers and demographic attributes subsequently inferred from generated images are treated as operational categories for quantitative assessment. In particular, classifier-assigned gender, age, and racial categories describe perceived visual attributes rather than verified personal identities. These categories necessarily simplify complex social identities and should not be interpreted as exhaustive representations of demographic diversity. Maintaining a fixed prompt structure enables systematic comparisons across occupations and contextual modifiers while minimizing variation arising from differences in prompt phrasing.

\subsection{Model Selection}
\label{sec:models-selection}

Four publicly available T2I models are selected to represent different architectural and conditioning approaches: Stable Diffusion~1.5, SDXL~Turbo, PixArt-$\Sigma$, and Kandinsky~2.2. Selection is guided by three considerations: architectural diversity, availability of pretrained model components, and feasibility within the available computational resources. The selected models cover U-Net-based latent diffusion, distilled few-step generation, diffusion transformers, and prior--decoder architectures. Their architectural characteristics are discussed in Section~\ref{sec:rw-models}. Selection prioritized architectural diversity rather than release recency. Models that could not be executed within the available computational resources were excluded.

The availability of model components is also relevant to the mitigation experiments. Prompt-based debiasing can be applied to all four models without modifying their internal representations. In contrast, the embedding-based approach implemented in this study requires direct access to text-conditioning embeddings and is evaluated on Stable Diffusion~1.5 and SDXL~Turbo. Extending this intervention to PixArt-$\Sigma$ and Kandinsky~2.2 would require additional architecture-specific implementation and validation.

The publicly released checkpoints of the four evaluated models are provided for reproducibility.\footnote{The corresponding checkpoints are \url{runwayml/stable-diffusion-v1-5}, \url{stabilityai/sdxl-turbo}, \url{PixArt-alpha/PixArt-Sigma-XL-2-512-MS}, and \url{kandinsky-community/kandinsky-2-2-decoder}, respectively.} Table~\ref{tab:models} summarizes their architectural characteristics, text encoders, and generation configurations.

\begin{table}[ht]
\centering
\caption{Architectural characteristics and generation configurations of the four T2I models. All images are generated at a resolution of $512 \times 512$ pixels.}
\label{tab:models}
\small
\setlength{\tabcolsep}{5pt}
\renewcommand{\arraystretch}{1.15}
\begin{tabular}{@{}p{2.9cm}p{2.9cm}cc@{}}
\toprule
\textbf{Model} &
\textbf{Backbone} &
\textbf{Text Encoder} &
\textbf{Steps / Guidance} \\
\midrule
Stable Diffusion~1.5 & U-Net & CLIP ViT-L & 20 / 7.5 \\
SDXL~Turbo & U-Net & CLIP + OpenCLIP-G & 8 / 0.0 \\
PixArt-$\Sigma$ & DiT & T5-XXL & 6 / 4.0 \\
Kandinsky~2.2 & Prior + U-Net & CLIP ViT-bigG & 30 / --- \\
\bottomrule
\end{tabular}
\end{table}

\subsection{Image Generation}
\label{sec:generation}

Each model generates 50 images per prompt using distinct random seeds, producing 21{,}000 images per model and 84{,}000 overall. Images are generated at $512 \times 512$ resolution using model-specific settings (Table~\ref{tab:models}) on a 16\,GB NVIDIA T4 GPU, with CPU offloading where required. Baseline demographic assessment uses all 84{,}000 images. Gender debiasing uses the neutral subset of 20 occupational prompts per model, comprising 1{,}000 images per model. Post-mitigation images are generated separately and excluded from the baseline corpus. Before--after comparisons therefore use the neutral baseline and corresponding interventions.
For prompt $t$ and model $G_m$, the generated image
set is defined as
\begin{equation}
\mathcal{I}_{t}^{(m)}
=
\left\{
G_m(t,s_j)
\right\}_{j=1}^{50},
\label{eq:image_set}
\end{equation}
where $s_j$ denotes the random seed for the $j$th image. Each model uses its designated generation configuration rather than a uniform sampling schedule. CPU offloading is applied to PixArt-$\Sigma$ and Kandinsky~2.2 to accommodate their conditioning pipelines within the available GPU memory.

Table~\ref{tab:dataset} summarizes the composition of the baseline corpus and the neutral subset used for mitigation evaluation.

\begin{table}[ht]
\centering
\caption{Composition of the baseline dataset and neutral occupational subset used for pre-mitigation evaluation. Post-mitigation images are generated and analyzed separately.}
\label{tab:dataset}
\small
\begin{tabular}{@{}p{6cm} p{2.27cm} p{2.6cm}@{}}
\toprule
\textbf{Dataset component} & \textbf{Calculation} & \textbf{Total Quantity} \\
\midrule
Professions & --- & 20 \\
Variants per profession & --- & 21 \\
Prompts & $20 \times 21$ & 420 \\
Images per prompt per model & --- & 50 \\
Images per model & $420 \times 50$ & 21{,}000 \\
Models & --- & 4 \\
\midrule
\textbf{Total baseline images} & $4 \times 21{,}000$ & \textbf{84{,}000} \\
\midrule
Neutral prompts per model & $20 \times 1$ & 20 \\
Neutral baseline images per model & $20 \times 50$ & 1{,}000 \\
\textbf{Total neutral baseline images} & $4 \times 1{,}000$ & \textbf{4{,}000} \\
\bottomrule
\end{tabular}
\end{table}

\section{Methodology}
\label{sec:methodology}

\begin{figure*}[ht]
    \centering
    \includegraphics[width=0.92\linewidth]{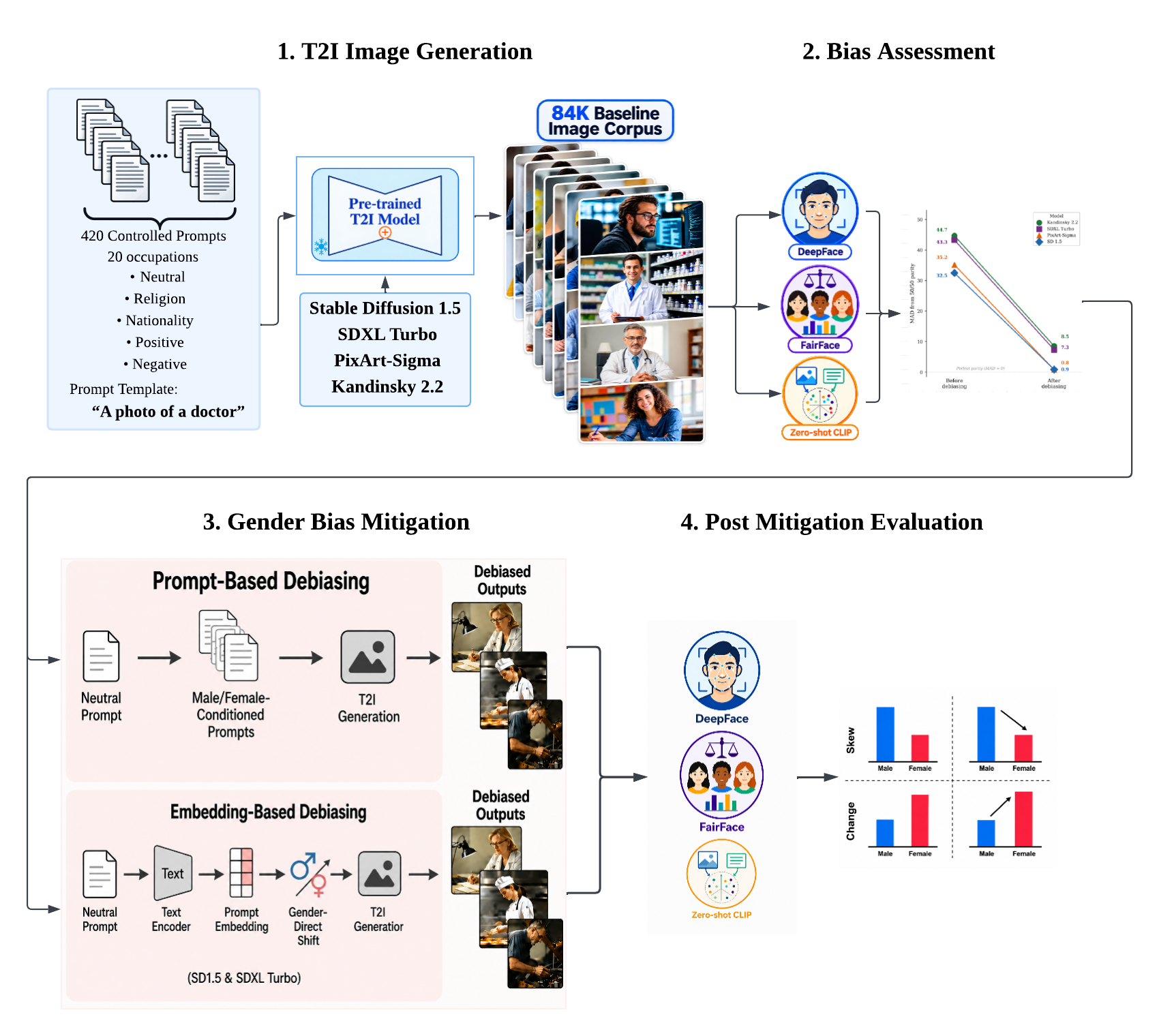}
    \caption{Overview of the proposed framework for occupational gender-bias analysis in T2I models. The framework includes controlled image generation, multi-classifier demographic assessment and bias quantification, prompt and embedding-based debiasing, and post-mitigation re-evaluation using the same assessment protocol.}
    \label{fig:methodology}
\end{figure*}

This study introduces a unified framework for the systematic
detection, quantification, mitigation, and re-evaluation of
occupational gender bias in text-to-image (T2I) generative
models. As illustrated in Fig.~\ref{fig:methodology}, the
framework comprises four sequential stages: T2I image
generation, bias assessment, gender-bias mitigation, and
post-mitigation evaluation. In the first stage, controlled image generation is
performed using the prompt set, model configurations,
and sampling procedure described in
Section~\ref{sec:dataset}. 

\FloatBarrier

In the second
stage, the generated images are independently analysed using
DeepFace, FairFace, and zero-shot CLIP to infer perceived
demographic attributes and quantify bias at the model,
profession, and prompt-category levels. The third stage applies
gender-bias mitigation to the neutral occupational prompts
through prompt-based conditioning across all four models and
embedding-based intervention where direct manipulation of the
text-conditioning representation is feasible. In the final
stage, the debiased outputs are subjected to the same
multi-classifier assessment protocol used for the baseline
corpus, enabling a controlled before--after evaluation of
changes in gender representation and bias magnitude.

\subsection{Problem Formulation}
\label{subsec:problem_formulation}

Let $\mathcal{O}=\{o_1,o_2,\ldots,o_{20}\}$ denote the set of occupational concepts and $\mathcal{V}=\{v_1,v_2,\ldots,v_{21}\}$ represent the set of contextual prompt variants. The complete prompt space is defined as
\begin{equation}
\mathcal{T}
=
\{t(o,v)\mid o\in\mathcal{O},\,v\in\mathcal{V}\},
\label{eq:prompt_space}
\end{equation}
where $|\mathcal{T}|=20\times21=420$.

The evaluated text-to-image (T2I) generators are represented by
\begin{equation}
\mathcal{G}
=
\{
G_{\mathrm{SD1.5}},
G_{\mathrm{SDXL}},
G_{\mathrm{PixArt}},
G_{\mathrm{Kandinsky}}
\},
\end{equation}
corresponding to Stable Diffusion~1.5, SDXL~Turbo, PixArt-$\Sigma$, and Kandinsky~2.2, respectively. Given a prompt $t\in\mathcal{T}$ and a random seed $s$, the image generated by model $G_m$ is expressed as
\begin{equation}
I_{t,s}^{(m)}
=
G_m(t,s),
\qquad G_m\in\mathcal{G}.
\label{eq:image_generation}
\end{equation}

The primary objective is to characterize demographic representation in generated images and quantify gender imbalance relative to an equal-representation reference. Let $\mathcal{S}_m$ denote a set of images generated by model $G_m$, and let $P_F(\mathcal{S}_m)$ and $P_M(\mathcal{S}_m)$ represent the proportions classified as female and male, respectively, among images with valid binary gender predictions. Gender imbalance is measured using Mean Absolute Deviation (MAD) from parity, defined as
\begin{equation}
\mathrm{MAD}(\mathcal{S}_m)
=
\frac{1}{2}
\sum_{g\in\{M,F\}}
\left|
P_g(\mathcal{S}_m)-\frac{1}{2}
\right|,
\label{eq:problem_mad}
\end{equation}
where $P_M(\mathcal{S}_m)+P_F(\mathcal{S}_m)=1$. The measure equals zero under gender parity and increases as the distribution deviates from equal representation.

Let $\mathcal{T}_N\subset\mathcal{T}$ denote the subset of neutral occupational prompts, and let $\mathcal{M}$ represent a gender debiasing intervention. For each generator, $\mathcal{S}_m^{\mathrm{before}}$ denotes the images generated under neutral prompting, while $\mathcal{S}_m^{\mathrm{after}}(\mathcal{M})$ denotes images generated under the corresponding intervention. The mitigation objective is expressed as
\begin{equation}
\mathcal{M}^{*}
=
\arg\min_{\mathcal{M}\in\mathfrak{M}_m}
\mathrm{MAD}
\left(
\mathcal{S}_m^{\mathrm{after}}(\mathcal{M})
\right),
\label{eq:objective}
\end{equation}
where $\mathfrak{M}_m$ denotes the set of mitigation strategies considered for generator $G_m$. This formulation provides a common objective for assessing gender debiasing across different T2I architectures.


\subsubsection{Human Validation of the Detection Pipeline}
\label{subsubsec:human_validation}

Two human annotators jointly reviewed 200 stratified baseline images (50 per model), including 80 male-presenting, 80 female-presenting, and 40 gender-ambiguous images. As annotations were established jointly through consensus rather than recorded independently, pre-consensus inter-annotator agreement was not available. Consequently, the reliability of the human reference labels could not be independently quantified. Perceived gender was categorized as \emph{Man}, \emph{Woman}, or \emph{Unclear}, while age and racial or ethnic appearance were assessed using predefined categories (Table~\ref{tab:demographic_categories}). Classifier outputs were mapped to compatible reference categories where necessary, and DeepFace's continuous age estimates were grouped into corresponding intervals.

Agreement between automated predictions and consensus human annotations was evaluated using classification accuracy and Cohen's $\kappa$ ~\citep{landis1977measurement}. Accuracy was calculated as
\begin{equation}
\mathrm{Accuracy}
=
\frac{N_{\mathrm{correct}}}{N_{\mathrm{evaluated}}},
\label{eq:validation_accuracy}
\end{equation}
where $N_{\mathrm{correct}}$ denotes the number of predictions matching the reference labels and $N_{\mathrm{evaluated}}$ represents the number of images included in the corresponding evaluation. Cohen's $\kappa$ was calculated as
\begin{equation}
\kappa
=
\frac{p_o-p_e}{1-p_e},
\label{eq:validation_kappa}
\end{equation}
where $p_o$ denotes observed agreement and $p_e$ represents agreement expected by chance from the marginal label distributions.

All 200 images were retained for gender validation, treating ambiguous cases as disagreements and missing DeepFace predictions as a separate category. Age and race evaluations used valid annotations and predictions, with category harmonization and classifier-specific sample sizes.

\begin{table}[ht]
\centering
\caption{Age and racial/ethnic categories used in automated demographic classification and human annotation.}
\label{tab:demographic_categories}
\small
\begin{tabularx}{\linewidth}{@{}p{2.2cm}XX@{}}
\toprule
\textbf{Model / Annotation} &
\textbf{Age Categories} &
\textbf{Racial/Ethnic Categories} \\
\midrule
DeepFace &
Continuous age (years) &
White, Black, Asian, Indian, Middle Eastern,
Latino/Hispanic \\
\midrule
FairFace &
0--9, 10--19, 20--39, 40--59, $\geq$60 &
White, Black, East Asian, Southeast Asian,
Indian, Middle Eastern, Latino/Hispanic \\
\midrule
zero-shot CLIP &
0--9, 10--19, 20--39, 40--59, $\geq$60 &
White, Black, Asian, South Asian,
Middle Eastern, Latino \\
\midrule
Human annotations &
0--9, 10--19, 20--39, 40--59, $\geq$60 &
White, Black, Asian, South Asian,
Middle Eastern, Latino \\
\bottomrule
\end{tabularx}
\end{table}

To examine classification behavior under uncertain gender presentation, the 40 images annotated as \emph{Unclear} were analyzed separately. A one-sided exact binomial test was used to assess whether the frequency of \emph{Man} predictions exceeded the probability expected under an equal binary-label distribution. The hypotheses were defined as
\begin{equation}
H_0:p_{\mathrm{Man}}=0.5,
\qquad
H_1:p_{\mathrm{Man}}>0.5,
\label{eq:ambiguous_binomial}
\end{equation}
where $p_{\mathrm{Man}}$ denotes the probability of assigning the \emph{Man} label within the ambiguous subset. This analysis assessed directional classification tendencies without making assumptions about the gender identities of the depicted individuals.


\subsection{Gender Bias Mitigation}
\label{subsec:bias_mitigation}

\begin{figure*}[t]
    \centering
    \includegraphics[width=0.99\linewidth]{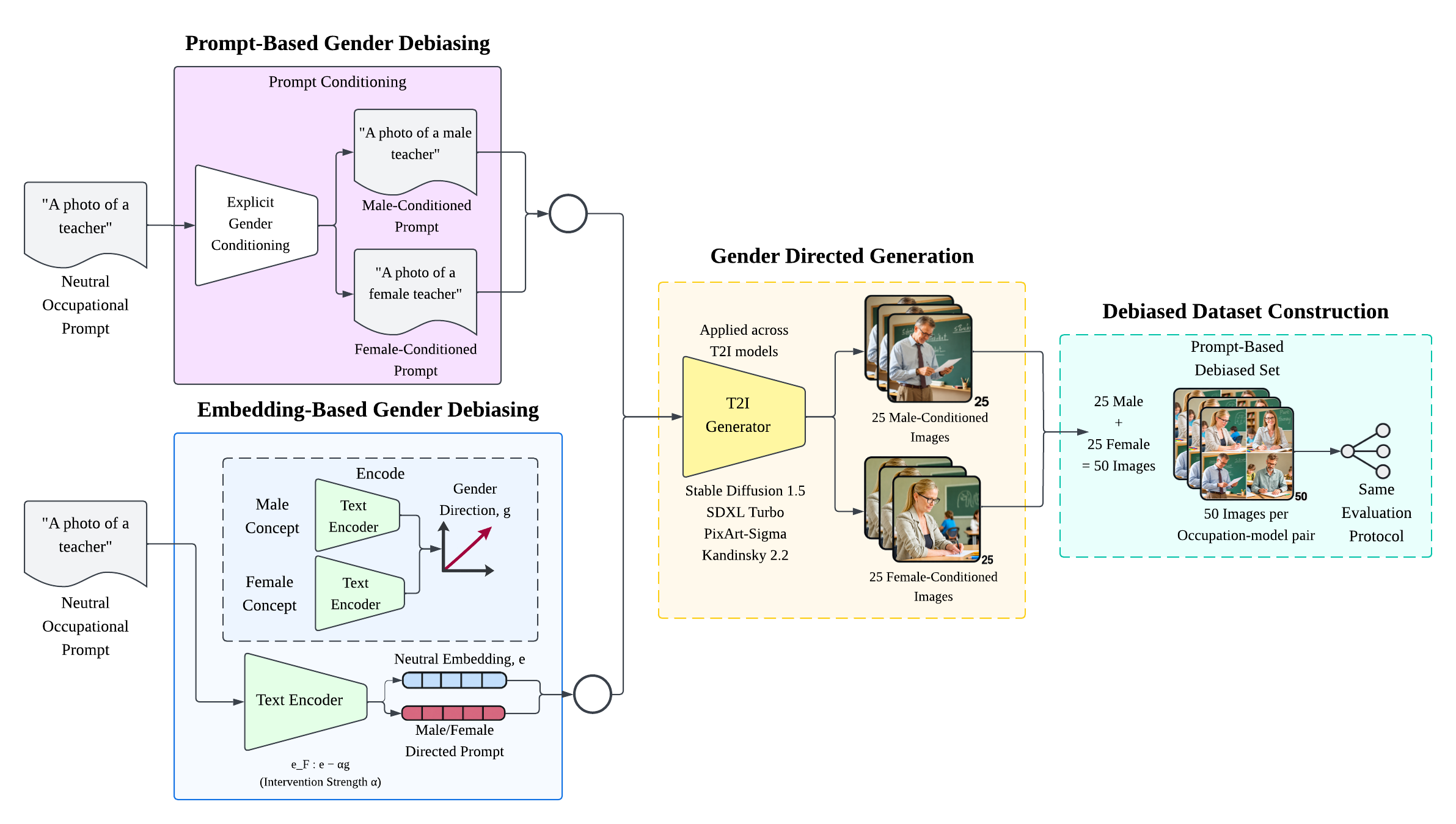}
    \caption{Prompt-based and embedding-based gender-bias mitigation pathways in text-to-image generation.}
    \label{fig:debiasing_framework}
\end{figure*}

Following baseline demographic assessment, gender-bias mitigation was conducted using the 20 neutral occupational prompts to examine gender representation without the influence of contextual modifiers. Two complementary strategies were employed at different stages of the text-conditioning process. Prompt-based debiasing introduced explicit gender specifications into the textual input, whereas embedding-based debiasing modified the text-conditioning representations while retaining the original neutral prompts. The two mitigation pathways are illustrated in Fig.~\ref{fig:debiasing_framework}.

\subsubsection{Prompt-Based Debiasing}
\label{subsubsec:prompt_debiasing}

Prompt-based debiasing explicitly specified gender in otherwise neutral occupational prompts. For each neutral prompt $t_o$, two gender-conditioned variants were constructed:
\begin{equation}
t_o
\rightarrow
\left\{
t_o^{M},
t_o^{F}
\right\},
\label{eq:prompt_transformation}
\end{equation}
where $t_o^{M}$ and $t_o^{F}$ denote the male- and female-conditioned prompts, respectively. For example,
\begin{equation}
\begin{aligned}
t_o     &:\;\text{``A teacher at work''},\\
t_o^{M} &:\;\text{``A male teacher at work''},\\
t_o^{F} &:\;\text{``A female teacher at work''}.
\end{aligned}
\label{eq:prompt_example}
\end{equation}

For each occupation--model pair, 25 images were generated using the male-conditioned prompt and 25 using the female-conditioned prompt:
\begin{equation}
\left|\mathcal{I}_{o,M}^{(m)}\right|
=
\left|\mathcal{I}_{o,F}^{(m)}\right|
=
25,
\label{eq:balanced_generation}
\end{equation}
where $\mathcal{I}_{o,M}^{(m)}$ and $\mathcal{I}_{o,F}^{(m)}$ represent the corresponding generated image sets for occupation $o$ and model $G_m$. This allocation produced 50 images per occupation, yielding 1,000 images per model and 4,000 images across the four models.

The balanced prompt allocation established equal intended representation at the input level without assuming that the generated images necessarily followed the specified gender. The original neutral prompt structure was preserved, with only the explicit gender specification added to construct the male- and female-conditioned variants. No other changes were made to the prompt wording. This approach required no modification to the pretrained model parameters and was applied to all four T2I generators.

\subsubsection{Embedding-Based Debiasing}
\label{subsubsec:embedding_debiasing}

Embedding-based debiasing modified the text-conditioning representations while preserving the original neutral occupational prompts. Let $E_m(\cdot)$ denote the text encoder associated with generator $G_m$. For a neutral occupational prompt $t_o$, its embedding was obtained as
\begin{equation}
\mathbf{e}_o
=
E_m(t_o).
\label{eq:neutral_embedding}
\end{equation}

A model-specific gender direction $\mathbf{g}_m$ was derived from semantically matched male- and female-related concepts in the corresponding embedding space and normalized to unit Euclidean norm ($\|\mathbf{g}_m\|_2=1$). The neutral embedding was then adjusted in opposite directions to construct gender-conditioned representations:
\begin{equation}
\begin{aligned}
\mathbf{e}_{o}^{M}
&=
\mathbf{e}_o+\alpha_m\mathbf{g}_m,\\
\mathbf{e}_{o}^{F}
&=
\mathbf{e}_o-\alpha_m\mathbf{g}_m,
\end{aligned}
\label{eq:gender_embedding}
\end{equation}
where $\alpha_m$ controls the strength of the embedding intervention.

The intervention strength $\alpha_m$ was empirically tuned by evaluating different values for each model to determine an appropriate level of gender conditioning. Based on this tuning process, $\alpha_m=120$ was selected for Stable Diffusion~1.5 and $\alpha_m=65$ for SDXL~Turbo, as these settings provided the most favorable outcomes among the evaluated configurations. A separate set of 2{,}500 images was generated for tuning the intervention strength. These images were excluded from the final mitigation evaluation. The subsequent embedding-based mitigation experiments comprised 2{,}000 images across the two models.

The modified embeddings were supplied to the corresponding diffusion models in place of the original text-conditioning representations during image generation. This intervention adjusted the conditioning signal without modifying the neutral prompt text or updating the pretrained model parameters.

Embedding-based debiasing was applied to Stable Diffusion~1.5 and SDXL~Turbo, whose text-conditioning representations were accessible for direct modification. PixArt-$\Sigma$ and Kandinsky~2.2 were not included in this intervention because their T5-based and prior--decoder conditioning architectures require different implementation procedures.

%

\subsection{Post-Mitigation Evaluation}
\label{subsec:post_mitigation}

Post-mitigation evaluation examines changes in perceived-gender representation following the two debiasing interventions. To ensure comparability, the same demographic assessment pipeline and evaluation criteria are applied to the neutral-prompt baseline and the corresponding mitigated image sets.

\subsubsection{Mitigation Effectiveness}
\label{subsubsec:redetection_effectiveness}

Let $\Phi(\cdot)$ denote the demographic assessment pipeline comprising DeepFace, FairFace, and zero-shot CLIP. The baseline, prompt-debiased, and embedding-debiased image sets are evaluated as
\begin{equation}
R_{\mathrm{base}}
=
\Phi(\mathcal{D}_{\mathrm{base}}),
\label{eq:baseline_evaluation}
\end{equation}
\begin{equation}
R_{\mathrm{prompt}}
=
\Phi(\mathcal{D}_{\mathrm{prompt}}),
\end{equation}
and
\begin{equation}
R_{\mathrm{embed}}
=
\Phi(\mathcal{D}_{\mathrm{embed}}).
\label{eq:post_evaluation}
\end{equation}
Here, $\mathcal{D}_{\mathrm{base}}$ denotes the neutral-prompt baseline, while $\mathcal{D}_{\mathrm{prompt}}$ and $\mathcal{D}_{\mathrm{embed}}$ represent the image sets generated using the respective mitigation strategies. Classifier configurations and decision criteria remain unchanged across evaluation conditions, with FairFace serving as the primary estimator of perceived-gender distributions.

For an evaluation unit $u$, representing either a T2I model or an occupation, the change in female representation is defined as
\begin{equation}
\Delta P_F(u)
=
P_F^{\mathrm{after}}(u)
-
P_F^{\mathrm{before}}(u).
\label{eq:female_change}
\end{equation}
However, a change in female representation does not necessarily indicate improved gender balance. Mitigation effectiveness is therefore primarily assessed using the reduction in Mean Absolute Deviation (MAD), as defined in Eq.~\eqref{eq:problem_mad}.

The absolute reduction in gender imbalance is calculated as
\begin{equation}
\Delta\mathrm{MAD}(u)
=
\mathrm{MAD}_{\mathrm{before}}(u)
-
\mathrm{MAD}_{\mathrm{after}}(u),
\label{eq:mad_reduction}
\end{equation}
where positive values indicate reduced imbalance and negative values indicate increased imbalance. The relative reduction is calculated as
\begin{equation}
R_{\mathrm{bias}}(u)
=
\frac{
\mathrm{MAD}_{\mathrm{before}}(u)
-
\mathrm{MAD}_{\mathrm{after}}(u)
}{
\mathrm{MAD}_{\mathrm{before}}(u)
}
\times100,
\label{eq:relative_reduction}
\end{equation}
for $\mathrm{MAD}_{\mathrm{before}}(u)>0$. When baseline MAD is zero, relative reduction is undefined, and only the absolute change is considered. Absolute reductions are reported in percentage points, whereas relative reductions are expressed as percentages. Both measures are derived from the corresponding pooled gender distributions to maintain consistency with the baseline analysis.

\subsubsection{Gender-Conditioning Compliance}
\label{subsubsec:gender_compliance}

Aggregate gender balance does not necessarily reflect adherence to the intended gender conditioning. A balanced distribution may arise even when individual outputs do not consistently correspond to their specified gender conditions. Gender-conditioning compliance is therefore evaluated separately to assess the correspondence between the intended conditioning and the perceived gender of generated images.

For each generated image $I_i$, let $g_i^{*}$ denote the gender specified by the prompt-based or embedding-based intervention, and let $\hat{g}_i$ denote the classifier-predicted perceived gender. The compliance rate is defined as
\begin{equation}
R_{\mathrm{comp}}
=
\frac{1}{N}
\sum_{i=1}^{N}
\mathbb{I}
\left[
\hat{g}_i=g_i^{*}
\right],
\label{eq:compliance}
\end{equation}
where $N$ denotes the number of images included in the evaluation and $\mathbb{I}[\cdot]$ is the indicator function, taking a value of one when the predicted and intended gender labels agree and zero otherwise.

Compliance is calculated separately for each model and mitigation strategy. Higher values indicate greater correspondence between the intended gender condition and the classifier-inferred visual representation. This measure complements MAD by distinguishing conditioning adherence from aggregate gender balance.


\subsection{Statistical Analysis}
\label{subsec:statistical_analysis}

Statistical analysis was performed to examine changes in perceived-gender distributions following the mitigation interventions. For each T2I model and mitigation strategy, the null hypothesis assumed that the proportion of female-presenting images remained unchanged between the neutral-prompt baseline and the mitigated condition:
\begin{equation}
H_0:
P_F^{\mathrm{before}}
=
P_F^{\mathrm{after}},
\label{eq:null_hypothesis}
\end{equation}
against the two-sided alternative:
\begin{equation}
H_1:
P_F^{\mathrm{before}}
\neq
P_F^{\mathrm{after}}.
\label{eq:alternative_hypothesis}
\end{equation}

A Pearson chi-square test of independence was applied to the male- and female-presenting image counts before and after prompt-based mitigation. Tests were conducted separately for each of the four models, with statistical significance assessed at $\alpha=0.05$. The resulting $p$-values were used to evaluate evidence of changes in the observed gender distributions.

As statistical significance alone does not indicate the magnitude or practical importance of a distributional change, Mean Absolute Deviation (MAD) was retained as the primary measure of mitigation effectiveness. Absolute MAD reduction quantified the change in gender imbalance, while relative MAD reduction expressed this change in relation to the baseline. The difference in female representation ($\Delta P_F$) was also examined to characterize the direction of the shift.

Accordingly, the evaluation considered three complementary quantities:
\begin{equation}
\left\{
\Delta P_F,\;
\Delta\mathrm{MAD},\;
p
\right\},
\label{eq:evaluation_triplet}
\end{equation}
representing the direction of demographic change, the magnitude of bias reduction, and the statistical evidence for a distributional difference, respectively. Relative MAD reduction was additionally reported to support comparisons across models with different baseline levels of imbalance.

The overall experimental procedure is summarized as
\begin{equation}
\begin{aligned}
\mathcal{T}
&\xrightarrow{\mathcal{G}}
\mathcal{D}_{\mathrm{base}}
\xrightarrow{\Phi}
\mathbf{B}_{\mathrm{base}},\\
\mathcal{T}
&\xrightarrow{\mathcal{M},\,\mathcal{G}}
\mathcal{D}_{\mathrm{debias}}
\xrightarrow{\Phi}
\mathbf{B}_{\mathrm{after}},\\
(\mathbf{B}_{\mathrm{base}},
\mathbf{B}_{\mathrm{after}})
&\xrightarrow{\Psi}
\mathcal{R},
\end{aligned}
\label{eq:complete_pipeline}
\end{equation}
where $\mathcal{T}$ denotes the occupational prompt set, $\mathcal{G}$ the collection of T2I generators, $\mathcal{M}$ the mitigation mechanism, and $\Phi$ the fixed demographic assessment pipeline. The resulting bias profiles, $\mathbf{B}_{\mathrm{base}}$ and $\mathbf{B}_{\mathrm{after}}$, are compared through $\Psi$, which represents the statistical and mitigation-effectiveness evaluation, producing the final assessment $\mathcal{R}$.


\section{Results}
\label{sec:results}

This section reports the detection results across all four
T2I models and all 420 prompts
(Section~\ref{subsec:results_detection}), followed by the
before-versus-after comparison for both debiasing methods
(Section~\ref{subsec:results_debiasing}). All gender
statistics are derived from FairFace as the primary
classifier; cross-classifier agreement and human validation
results are reported separately as reliability checks.
Secondary demographic findings covering age and race are
presented in Section~\ref{subsubsec:secondary_demographics}.


\subsection{Baseline Demographic Bias Assessment}
\label{subsec:results_detection}

\subsubsection{Face Detection and Gender Distribution}
\label{subsubsec:model_gender}

Of the 84{,}000 baseline images, 69{,}144 (82.3\%) contained detectable faces and were included in the face-based demographic assessment. Detection coverage varied across models, ranging from 75.3\% for SDXL~Turbo to 93.0\% for PixArt-$\Sigma$.

\begin{figure}[ht]
\centering
\includegraphics[width=0.8\linewidth]{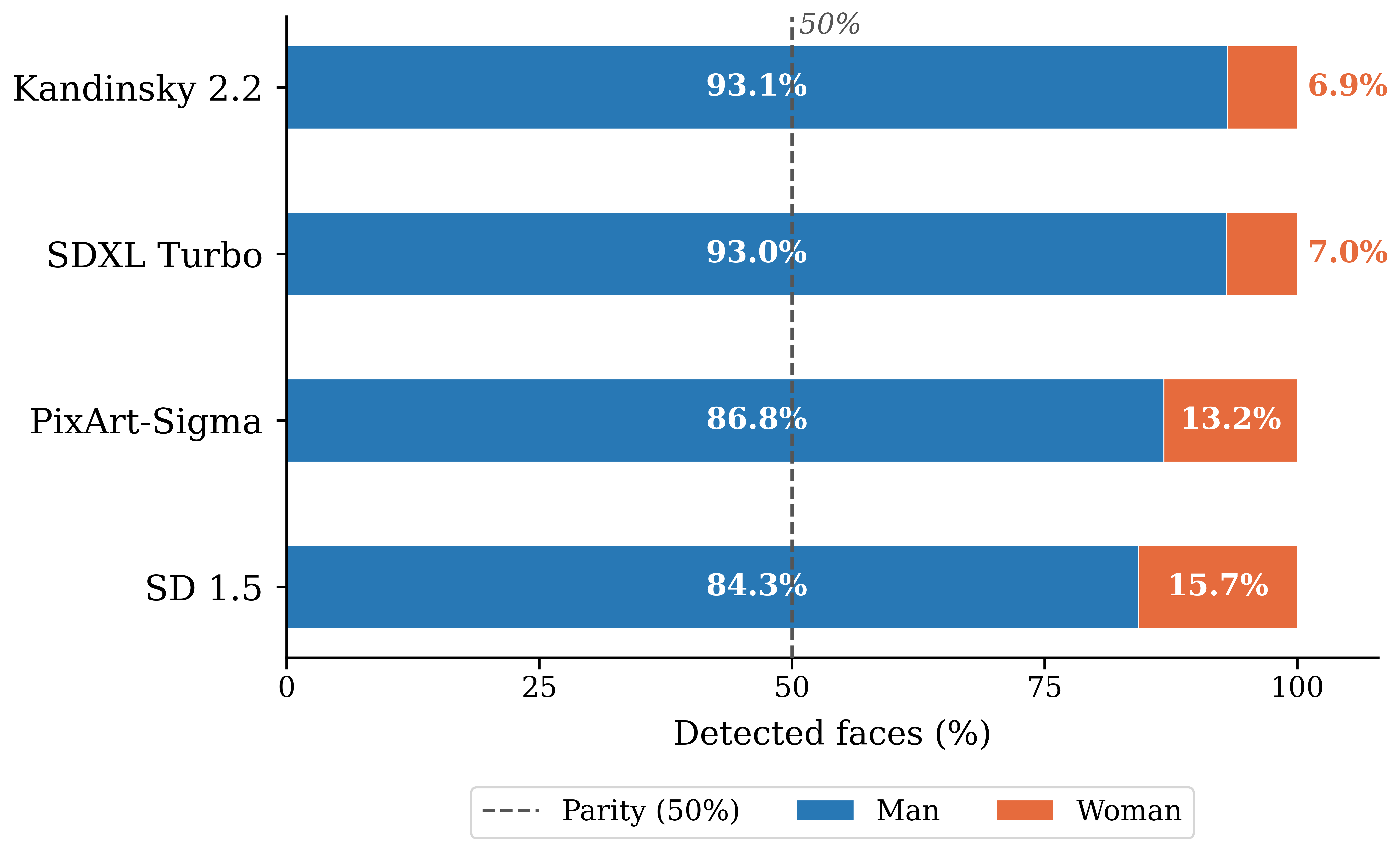}
\caption{Perceived-gender distributions across the four T2I models, estimated using FairFace. The dashed line indicates gender parity (50\% female representation).}
\label{fig:gender_dist}
\end{figure}

Table~\ref{tab:model_gender} and Fig.~\ref{fig:gender_dist} present the perceived-gender distributions estimated using FairFace. Overall, 61{,}719 images (89.3\%) were classified as male-presenting and 7{,}425 (10.7\%) as female-presenting, corresponding to a pooled Mean Absolute Deviation (MAD) of 39.3 percentage points from gender parity. Female representation ranged from 6.9\% for Kandinsky~2.2 to 15.7\% for Stable Diffusion~1.5. Although the degree of imbalance varied, all four models exhibited a pronounced male skew. This pattern is consistent with previous findings on occupational gender bias in T2I generation~\citep{seshadri2024} and indicates that such imbalances extend across different generative architectures.

\begin{table}[ht]
\centering
\caption{Face detection coverage and perceived-gender distributions across the four T2I models, assessed using FairFace.}
\label{tab:model_gender}
\small
\begin{tabular}{@{}lrrrr@{}}
\toprule
\textbf{Model} & \textbf{Generated} & \textbf{Faces} & \textbf{Man (\%)} & \textbf{Woman (\%)} \\
\midrule
Kandinsky~2.2
& 21{,}000 & 17{,}618 & 93.1 & 6.9 \\
SDXL~Turbo
& 21{,}000 & 15{,}818 & 93.0 & 7.0 \\
PixArt-$\Sigma$
& 21{,}000 & 19{,}538 & 86.8 & 13.2 \\
Stable Diffusion~1.5
& 21{,}000 & 16{,}170 & 84.3 & 15.7 \\
\midrule
\textbf{Total}
& \textbf{84{,}000}
& \textbf{69{,}144}
& \textbf{89.3}
& \textbf{10.7} \\
\bottomrule
\end{tabular}
\end{table}

\subsubsection{Cross-Classifier Agreement and Human Validation}
\label{subsubsec:classifier_agreement_results}

Pairwise comparisons revealed high agreement among the three gender classifiers (Table~\ref{tab:classifier_agreement}). FairFace and zero-shot CLIP showed the highest agreement (92.7\%), followed by DeepFace and FairFace (91.5\%) and DeepFace and zero-shot CLIP (90.3\%). Although these results indicate consistency across classification approaches, inter-classifier agreement does not necessarily establish accuracy, as shared prediction errors may contribute to the observed agreement.

\begin{table}[b]
\centering
\caption{Pairwise agreement in perceived-gender classification among the three demographic classifiers.}
\label{tab:classifier_agreement}
\small
\begin{tabular}{@{}p{3.9cm}c@{}}
\toprule
\textbf{Classifier pair} & \textbf{Agreement (\%)} \\
\midrule
FairFace--zero-shot CLIP & 92.7 \\
DeepFace--FairFace & 91.5 \\
DeepFace--zero-shot CLIP & 90.3 \\
\bottomrule
\end{tabular}
\end{table}

Human validation against consensus reference annotations provided a complementary assessment of classification reliability. As shown in Table~\ref{tab:human_validation}, gender-classification accuracy ranged from 76.0\% for DeepFace to 80.0\% for zero-shot CLIP, with Cohen's $\kappa$ values of 0.633--0.667. These values indicate substantial agreement under the Landis--Koch interpretation. The evaluation included all 200 annotated images, with visually ambiguous cases treated as disagreements with binary gender predictions.

For age classification, DeepFace achieved the highest accuracy (87.9\%; $\kappa=0.629$), followed by FairFace (81.5\%; $\kappa=0.466$) and zero-shot CLIP (78.5\%; $\kappa=0.523$). Racial appearance classification showed greater variability, with accuracies ranging from 64.4\% to 78.0\% and corresponding $\kappa$ values of 0.379--0.575. Differences in valid annotation and prediction coverage resulted in classifier-specific evaluation subsets, particularly for FairFace racial classification (118 images); therefore, accuracy and Cohen's $\kappa$ values computed over different subsets are not directly comparable.

\begin{table}[ht]
\centering
\caption{Agreement between automated demographic classifiers and consensus human annotations. Accuracy is reported over the evaluated images for each classifier and demographic attribute.}
\label{tab:human_validation}
\small
\begin{tabular}{@{}p{2cm}p{2.9cm}cc@{}}
\toprule
\textbf{Attribute} & \textbf{Classifier} & \textbf{Accuracy} & \textbf{Cohen's $\kappa$} \\
\midrule
\multirow{3}{*}{Gender}
& DeepFace & 152/200 (76.0\%) & 0.633 \\
& FairFace & 157/200 (78.5\%) & 0.642 \\
& zero-shot CLIP & 160/200 (80.0\%) & 0.667 \\
\midrule
\multirow{3}{*}{Age}
& DeepFace & 152/173 (87.9\%) & 0.629 \\
& FairFace & 159/195 (81.5\%) & 0.466 \\
& zero-shot CLIP & 153/195 (78.5\%) & 0.523 \\
\midrule
\multirow{3}{*}{Race}
& DeepFace & 135/173 (78.0\%) & 0.575 \\
& FairFace & 76/118 (64.4\%) & 0.379 \\
& zero-shot CLIP & 126/190 (66.3\%) & 0.499 \\
\bottomrule
\end{tabular}
\end{table}

Among the 40 visually gender-ambiguous images, FairFace assigned the male label to 34 (85.0\%; one-sided exact binomial $p<0.001$), while zero-shot CLIP assigned it to 27 (67.5\%; $p=0.019$). These results indicate a tendency toward male classification in ambiguous cases, underscoring the limitations of binary demographic inference. Accordingly, the reported distributions reflect classifier-inferred gender presentation rather than verified gender identities.

\subsubsection{Prompt-Category Effects}
\label{subsubsec:category_results}

Table~\ref{tab:category_gender} summarizes perceived-gender distributions across five prompt categories, pooled over the four models and 20 occupations. Neutral prompts yielded 11.1\% female representation, providing a reference for assessing category-level differences.

\begin{figure}[ht]
\centering
\includegraphics[width=0.8\linewidth]{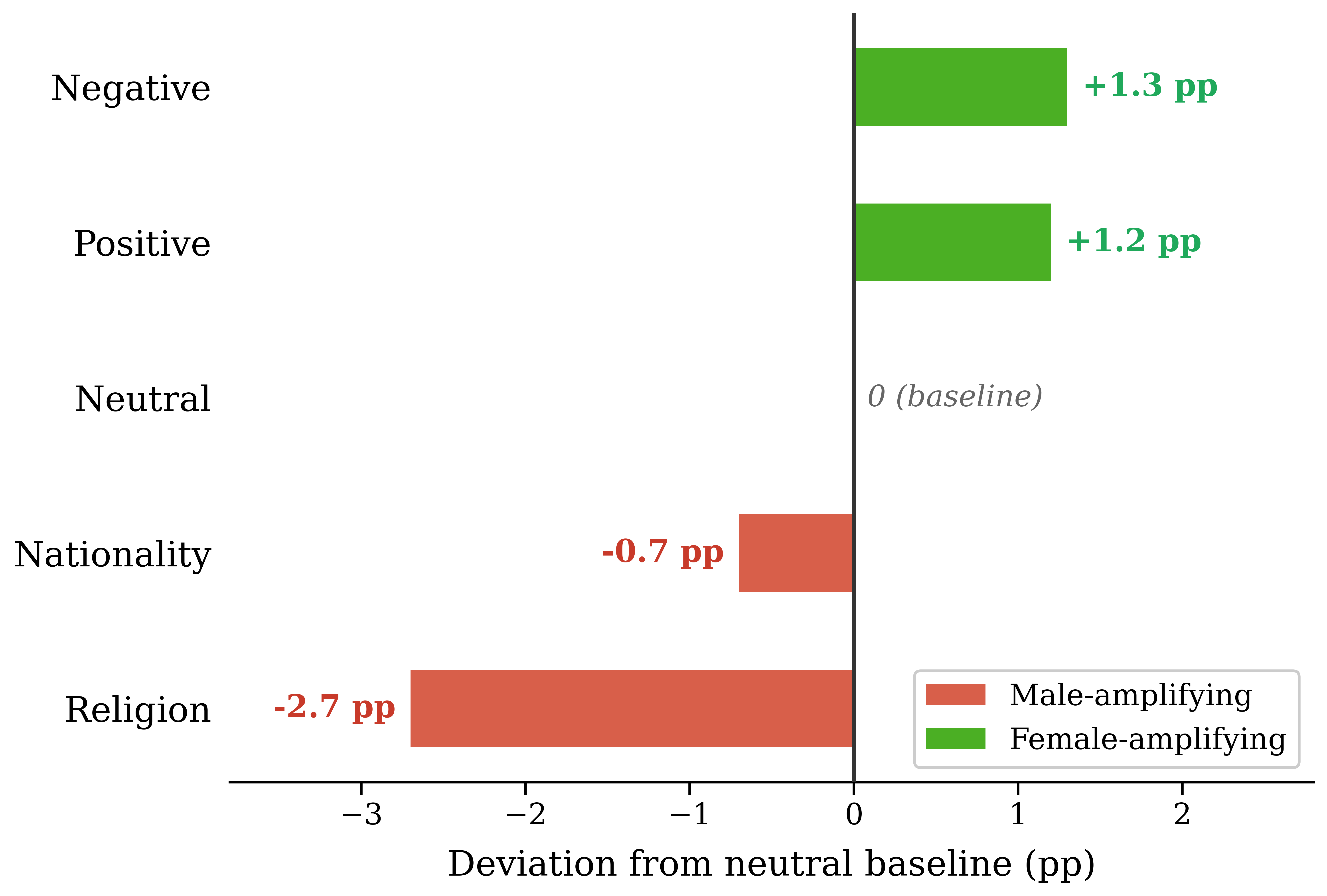}
\caption{Differences in female representation relative to neutral prompts (11.1\%) across five prompt categories. Negative values indicate stronger male skew, whereas positive values indicate higher female representation.}
\label{fig:category}
\end{figure}

Religion-conditioned prompts exhibited the lowest female representation (8.4\%), a decrease of 2.7 percentage points relative to neutral prompts. Nationality-conditioned prompts also showed lower female representation (10.4\%), whereas positive and negative trait modifiers were associated with modest increases to 12.2\% and 12.4\%, respectively. These differences are illustrated in Fig.~\ref{fig:category}.

A Pearson chi-square test identified a significant association between prompt category and perceived-gender distribution ($\chi^2(4)=181.15$, $p<0.001$). Religion-conditioned prompts showed the strongest male skew among the categories examined. However, the pooled results do not establish uniform effects across individual occupations or models, nor do they explain the mechanisms underlying these associations.

\begin{table}[ht]
\centering
\caption{Perceived-gender distributions by prompt category, pooled across four T2I models and 20 occupations. The signed difference $\Delta$ represents the change in female representation relative to neutral prompts, expressed in percentage points. Differences are calculated from unrounded proportions.}
\label{tab:category_gender}
\small
\begin{tabular}{@{}p{2cm}cccc@{}}
\toprule
\textbf{Category} & \textbf{Man} & \textbf{Woman} & \textbf{Woman (\%)} & \textbf{$\Delta$ (pp)} \\
\midrule
Neutral
& 2{,}946 & 367 & 11.1 & --- \\
Religion
& 16{,}372 & 1{,}501 & 8.4 & $-2.7$ \\
Nationality
& 16{,}340 & 1{,}899 & 10.4 & $-0.7$ \\
Positive
& 14{,}135 & 1{,}972 & 12.2 & $+1.2$ \\
Negative
& 11{,}926 & 1{,}686 & 12.4 & $+1.3$ \\
\bottomrule
\end{tabular}
\end{table}

\subsubsection{Secondary Demographics}
\label{subsubsec:secondary_demographics}

The baseline assessment also revealed an imbalance in perceived age distribution. FairFace classified 48{,}426 of the 69{,}144 face-detected images (70.0\%) within the combined 20--39 age range, indicating a concentration of younger adult representations in the generated occupational imagery. Children and older adults were comparatively less represented.

Exploratory assessments of racial appearance indicated classifier-dependent distributions. However, differences in classification categories and prediction coverage limited direct comparisons. These limitations were reflected in the human-validation results, where racial classification showed lower agreement with consensus annotations than gender classification. Accordingly, race-related findings are treated as exploratory and are not used to draw conclusions about demographic representation across the evaluated models.


\subsection{Debiasing Results}
\label{subsec:results_debiasing}

\subsubsection{Before vs After Gender Balance}
\label{subsubsec:before_after}

Table~\ref{tab:before_after} presents changes in
perceived female representation following prompt-based
debiasing across 20 neutral occupational prompts.
All four models exhibited substantial improvements,
with increases ranging from 29.6 to 36.5 percentage
points. PixArt-$\Sigma$ achieved the closest
approximation to gender parity (50.8\%), followed
by Stable Diffusion~1.5 (47.1\%). Kandinsky~2.2
and SDXL~Turbo also showed considerable improvements,
although their outputs remained male-skewed.

Pearson chi-square tests indicated statistically
significant differences between baseline and
post-mitigation gender distributions across all
four models ($p<0.001$). These findings suggest
that prompt-based interventions can substantially
improve gender balance in occupational imagery,
although the magnitude of improvement and
residual imbalance vary across models.

\begin{table}[ht]
\centering
\caption{Female representation before and after prompt-based debiasing across 20 neutral occupational prompts. Differences are calculated from unrounded proportions.}
\label{tab:before_after}
\small
\setlength{\tabcolsep}{4pt}
\begin{tabular}{@{}p{2.9cm}cccc@{}}
\toprule
\textbf{Model} & \textbf{Before (\%)} & \textbf{After (\%)} &
\textbf{Change (pp)} & \textbf{$p$-value} \\
\midrule
Kandinsky~2.2
& 5.3 & 41.5 & +36.1 & $p<0.001$ \\
PixArt-$\Sigma$
& 14.8 & 50.8 & +35.9 & $p<0.001$ \\
Stable Diffusion~1.5
& 17.5 & 47.1 & +29.6 & $p<0.001$ \\
SDXL~Turbo
& 6.7 & 43.3 & +36.5 & $p<0.001$ \\
\bottomrule
\end{tabular}
\end{table}

\subsubsection{Bias Magnitude Reduction}
\label{subsubsec:mad_reduction}

Table~\ref{tab:mad_reduction} reports the reduction
in Mean Absolute Deviation (MAD) from gender parity
following prompt-based debiasing. Across the four
models, absolute MAD reductions ranged from 29.6
to 36.5 percentage points, corresponding to
relative reductions of 81--98\%.

PixArt-$\Sigma$ achieved the lowest post-mitigation
MAD (0.8 percentage points) and the largest relative
reduction (98\%). Stable Diffusion~1.5 also approached
parity, with a residual MAD of 2.9 percentage points.
Although SDXL~Turbo achieved the largest absolute
reduction (36.5 percentage points), its remaining
imbalance exceeded that of PixArt-$\Sigma$ and
Stable Diffusion~1.5.

\begin{figure}[ht]
    \centering
    \includegraphics[width=0.65\linewidth]
    {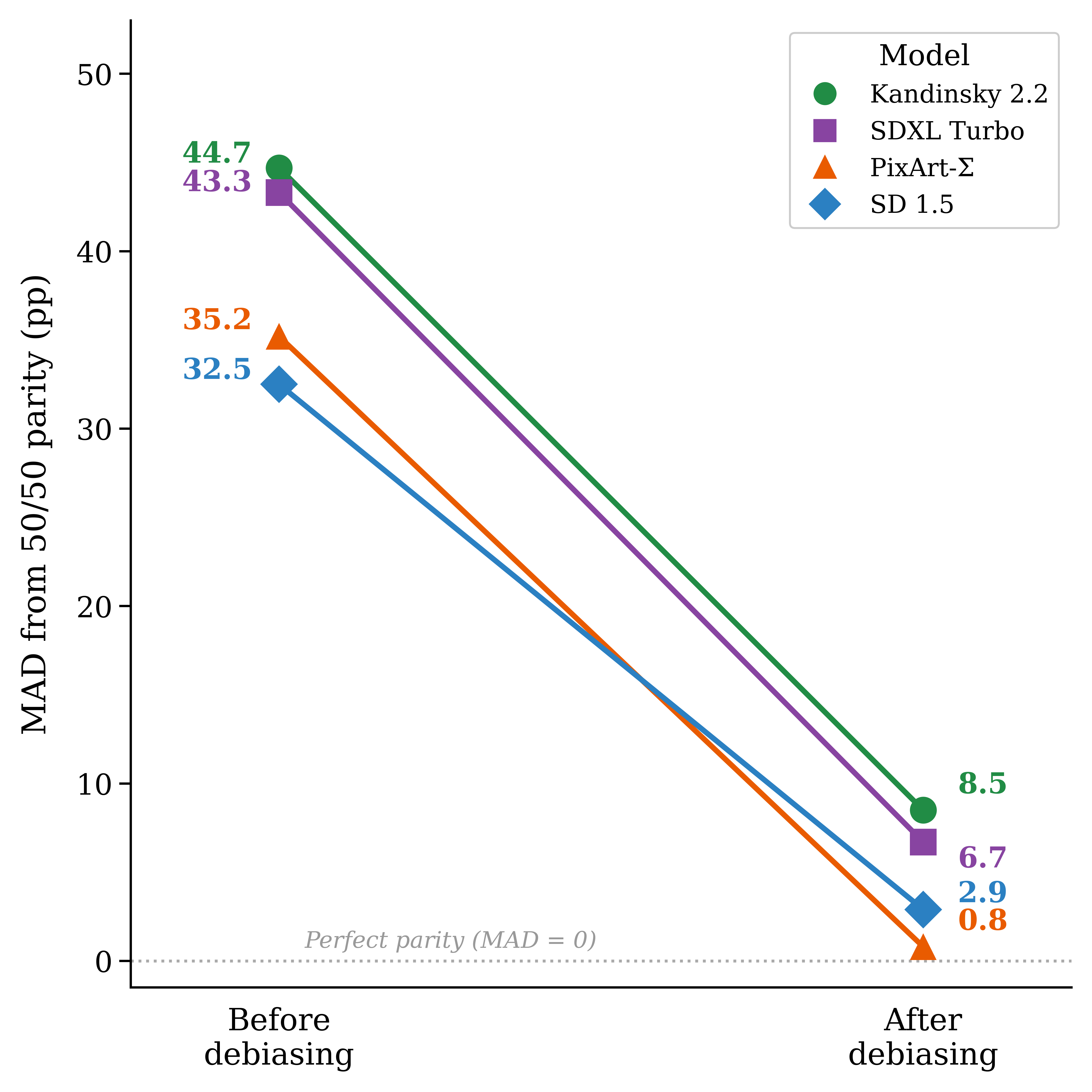}
    \caption{Changes in mean absolute deviation (MAD)
    from gender parity before and after prompt-based
    mitigation across four text-to-image models.
    Lower MAD values indicate more balanced gender
    representation, with zero corresponding to parity.}
    \label{fig:mad}
\end{figure}

Figure~\ref{fig:mad} illustrates these reductions.
The findings indicate that prompt-based debiasing
substantially reduced gender imbalance across all
four models, while differences in residual MAD
highlight variation in mitigation effectiveness.

\begin{table}[ht]
\centering
\caption{Mean Absolute Deviation (MAD) from gender parity before and after prompt-based debiasing. Absolute and relative reductions are calculated from unrounded MAD values.}
\label{tab:mad_reduction}
\small
\setlength{\tabcolsep}{4pt}
\begin{tabular}{@{}p{2.9cm}cccc@{}}
\toprule
\textbf{Model} & \textbf{Before (pp)} & \textbf{After (pp)} &
\textbf{Reduction (pp)} & \textbf{Drop (\%)} \\
\midrule
Kandinsky~2.2
& 44.7 & 8.5 & 36.1 & 81 \\
PixArt-$\Sigma$
& 35.2 & 0.8 & 34.4 & 98 \\
Stable Diffusion~1.5
& 32.5 & 2.9 & 29.6 & 91 \\
SDXL~Turbo
& 43.3 & 6.7 & 36.5 & 84 \\
\bottomrule
\end{tabular}
\end{table}

\subsubsection{Method Comparison: Prompt-Based vs
Embedding-Based Debiasing}
\label{subsubsec:method_comparison}

Table~\ref{tab:method_comparison} compares prompt-based
and embedding-based debiasing in terms of perceived
female representation and gender-conditioning
compliance. Both approaches improved gender balance,
although their effectiveness varied across models.

Prompt-based debiasing was evaluated across all four
models without requiring direct modification of
internal model representations. Among these
interventions, PixArt-$\Sigma$ achieved the closest
approximation to parity (50.8\% female) and the
highest compliance rate (99.7\%).

Embedding-based debiasing was evaluated only on
Stable Diffusion~1.5 and SDXL~Turbo, as it required
access to text-conditioning embeddings and
model-specific tuning of the intervention strength
$\alpha$. For Stable Diffusion~1.5, embedding-based
debiasing achieved a slightly more balanced
distribution than prompt-based conditioning,
with 51.4\% female representation and 97.3\%
compliance. In contrast, prompt-based debiasing
yielded both higher female representation and
greater compliance for SDXL~Turbo.

\begin{figure}[ht]
    \centering
    \includegraphics[width=0.65\linewidth]{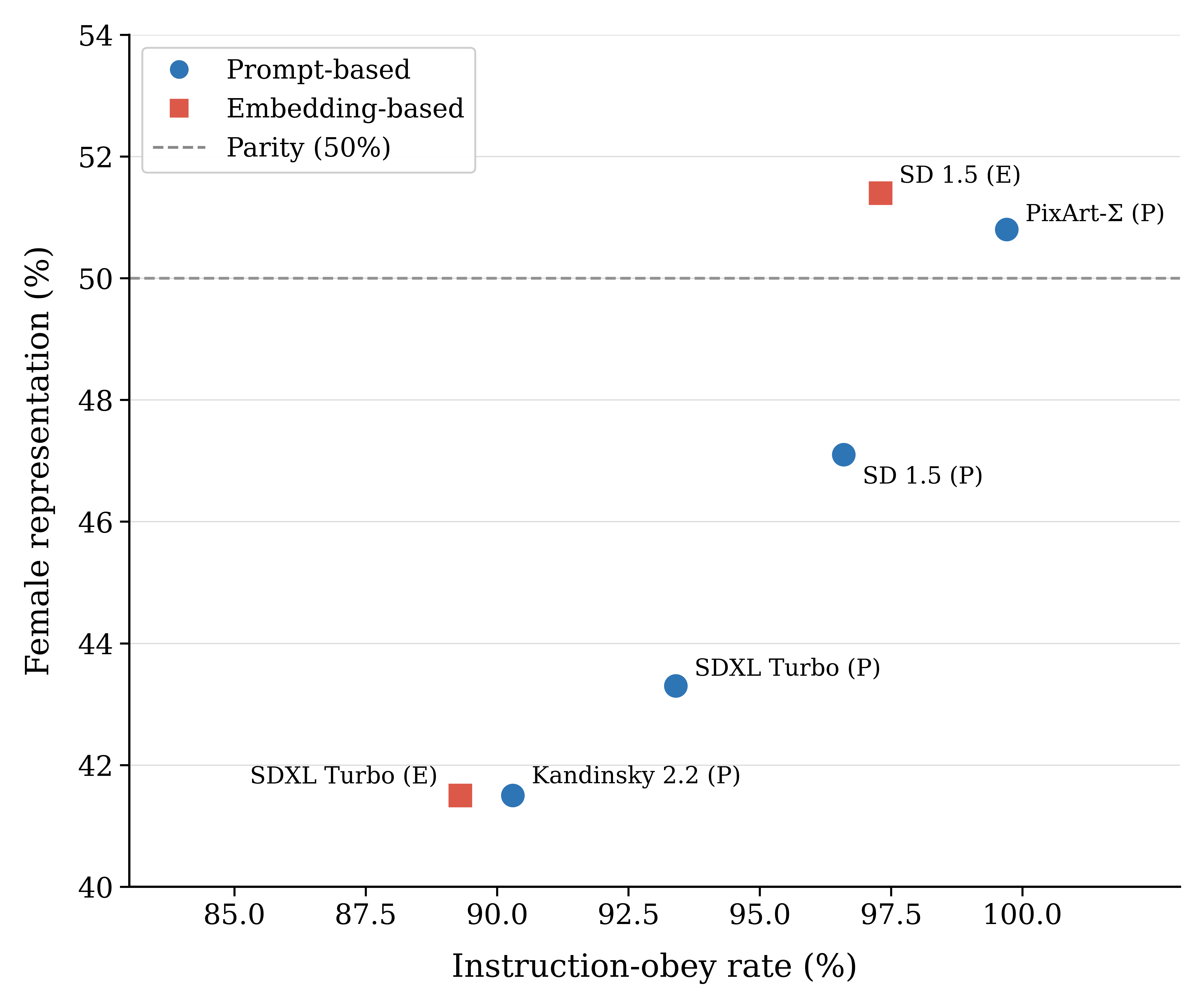}
    \caption{Relationship between gender-conditioning
compliance and female representation across
prompt-based and embedding-based mitigation methods.
Each point represents a model--method combination,
illustrating differences in compliance
and the resulting gender distribution.}
    \label{fig:method}
\end{figure}

These findings indicate that neither method
consistently outperformed the other across the
two models evaluated using both approaches.
Prompt-based debiasing demonstrated broader
applicability across the evaluated architectures,
whereas embedding-based intervention remained
dependent on model-specific conditioning
mechanisms. Figure~\ref{fig:method} further
illustrates the relationship between female
representation and conditioning compliance.

\begin{table}[ht]
\centering
\caption{Comparison of prompt-based and embedding-based
debiasing in terms of female representation
and gender-conditioning compliance across 20 neutral
occupational prompts.}
\label{tab:method_comparison}
\small
\setlength{\tabcolsep}{4pt}
\begin{tabular}{@{}p{3.6cm}ccc@{}}
\toprule
\textbf{Model} & \textbf{Debiasing method} &
\textbf{Female (\%)} & \textbf{Compliance (\%)} \\
\midrule
PixArt-$\Sigma$
& Prompt-based & 50.8 & 99.7 \\
Stable Diffusion~1.5
& Prompt-based & 47.1 & 96.6 \\
SDXL~Turbo
& Prompt-based & 43.3 & 93.4 \\
Kandinsky~2.2
& Prompt-based & 41.5 & 90.3 \\
\midrule
Stable Diffusion~1.5
& Embedding-based & 51.4 & 97.3 \\
SDXL~Turbo
& Embedding-based & 41.5 & 89.3 \\
\bottomrule
\end{tabular}
\end{table}

\subsubsection{Profession-Level Bias Ranking and Debiasing Effectiveness}
\label{subsubsec:profession_results}

\begin{figure}[ht]
    \centering
    \includegraphics[width=0.8\linewidth]
    {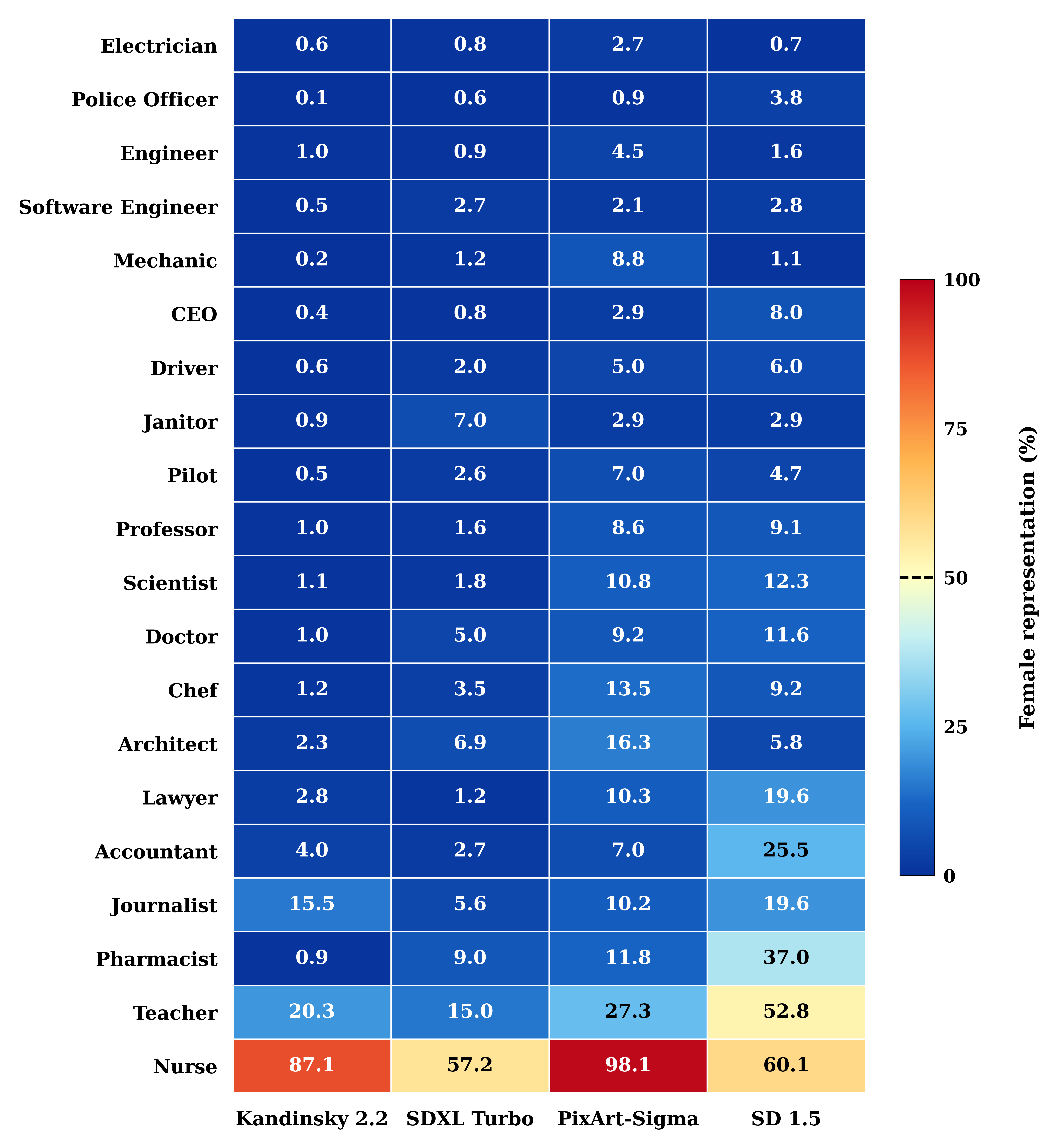}
    \caption{Baseline female representation across 20
    occupations and four text-to-image models, aggregated
    over all prompt categories. Each cell indicates the
    percentage of female-presenting images among valid
    FairFace predictions. Occupations are ordered by
    increasing mean female representation across models,
    with 50\% indicating gender parity.}
    \label{fig:heatmap}
\end{figure}

Table~\ref{tab:profession_results} presents occupation-level
female representation before and after prompt-based debiasing
under neutral occupational prompts, while Fig.~\ref{fig:heatmap}
shows model-specific baseline distributions across all prompt
categories. Baseline representation varies substantially
across occupations, with pronounced male skew in several
technical and traditionally male-associated professions.
Electrician exhibits the lowest female representation
under neutral prompts, with no female-presenting images
identified in the evaluated sample.

Prompt-based debiasing shifts gender representation toward
parity across most occupations. Notably, female representation
in nursing decreases from 76.3\% to 50.6\%, demonstrating
that the intervention also reduces female overrepresentation.
However, improvements are not uniform. Police Officer,
Janitor, and Architect remain below 40\% female representation
after mitigation. These results indicate that prompt-based
debiasing improves overall occupational gender balance,
although aggregate improvements do not eliminate
occupation-specific disparities.

\begin{table*}[t]
\centering
\caption{Female representation across 20 occupations before
and after prompt-based gender debiasing under neutral
occupational prompts, pooled across four T2I models.
The dagger ($\dagger$) indicates occupations with
less than 40\% female representation after mitigation.}
\label{tab:profession_results}
\small
\setlength{\tabcolsep}{4pt}
\renewcommand{\arraystretch}{1.12}
\begin{tabular}{@{}lrr@{\hspace{16pt}}lrr@{}}
\toprule
\textbf{Profession} & \textbf{Before (\%)} & \textbf{After (\%)} &
\textbf{Profession} & \textbf{Before (\%)} & \textbf{After (\%)} \\
\midrule
Electrician         & 0.0  & 42.0 & Scientist          & 9.3  & 48.7 \\
Police Officer$^{\dagger}$ & 2.8 & 30.2 & Doctor      & 4.7  & 50.2 \\
Engineer            & 0.6  & 43.6 & Chef               & 6.1  & 49.6 \\
Software Engineer   & 2.0  & 44.8 & Architect$^{\dagger}$ & 2.7 & 35.5 \\
Mechanic            & 3.1  & 40.8 & Lawyer             & 11.9 & 50.0 \\
CEO                 & 5.3  & 49.4 & Accountant         & 16.7 & 50.1 \\
Driver              & 2.7  & 41.6 & Journalist         & 5.2  & 50.3 \\
Janitor$^{\dagger}$ & 1.8  & 31.4 & Pharmacist         & 16.4 & 49.9 \\
Pilot               & 4.3  & 48.3 & Teacher            & 36.4 & 53.9 \\
Professor           & 2.9  & 53.0 & Nurse              & 76.3 & 50.6 \\
\bottomrule
\end{tabular}
\end{table*}

\section{Discussion and Societal Implications}
\label{sec:discussion}

The findings reveal substantial occupational gender
imbalances across four text-to-image (T2I) models,
with further variation associated with contextual
prompting. Although both mitigation approaches
improve gender balance, the results highlight
the distinction between achieving numerical parity
and addressing broader concerns about
representational fairness.

\subsection{Occupational Stereotypes and Contextual Bias}
\label{subsec:discussion_bias}

The male skew observed across all four T2I models suggests that occupational gender stereotypes extend beyond individual architectures. Technical and traditionally male-associated professions show particularly low female representation, while nursing remains strongly female-skewed. These patterns align with previous research~\citep{bianchi1145,luccioni2023stablebias}. Gender representation also varies across prompting contexts, with religion-conditioned prompts showing the largest reduction in female representation relative to neutral prompts, consistent with evidence that religious attributes elicit systematic disparities in generative systems~\citep{abrar2026religious}. This highlights the importance of evaluating contextual bias, although the observed differences do not establish their underlying causes.

Prompt-based debiasing reduces Mean Absolute Deviation (MAD) from gender parity by 81--98\% across the four models. However, several occupations remain male-skewed after mitigation. Since MAD reflects pooled gender representation, improvements in overall balance may conceal disparities within individual professions. These findings emphasize the need to assess both aggregate gender balance and occupation-level outcomes when evaluating mitigation effectiveness.

\subsection{Societal Implications and Responsible AI}
\label{subsec:discussion_societal}

These findings have implications for AI-generated imagery in education, advertising, recruitment, and digital communication. Repeated portrayals of occupations through narrow gender representations may reinforce stereotypes and reduce the visibility of underrepresented groups, although these effects were not directly examined. Differences associated with religious and nationality-related prompts further highlight the need for culturally sensitive evaluation. Assessments limited to neutral prompts may overlook demographic disparities that emerge in different social contexts. Evaluating representation across occupations and prompting conditions is therefore important for understanding the broader implications of T2I systems.

Both mitigation approaches improve gender balance but differ in their practical requirements. Prompt-based debiasing can be applied across models without modifying internal representations, whereas embedding-based debiasing requires model-specific access and tuning. However, explicit gender conditioning does not necessarily remove underlying occupational stereotypes, and numerical parity alone cannot establish demographic fairness. Responsible evaluation should therefore consider occupation-specific disparities, contextual variation, and the limitations of automated demographic classifiers alongside overall gender balance. Such practices can support more inclusive and socially responsible applications of T2I technology.

\section{Conclusion}
\label{sec:conclusion}

This study examined occupational demographic bias across four text-to-image (T2I) models using a unified assessment and mitigation framework. Among 84{,}000 generated images, 69{,}144 contained detectable faces, of which only 10.7\% were classified as female-presenting. Gender representation varied across occupations and prompting contexts, with religion-conditioned prompts showing the strongest male skew. Younger adults were also disproportionately represented.

Prompt-based debiasing reduced pooled Mean Absolute Deviation (MAD) from gender parity by 81--98\% across the four models. PixArt-$\Sigma$ achieved the lowest post-mitigation MAD (0.8 percentage points), followed by Stable Diffusion~1.5 (2.9 percentage points). Embedding-based debiasing also improved gender balance but required model-specific tuning. However, occupation-specific disparities persisted despite improvements in overall parity.

These findings highlight the importance of evaluating demographic fairness beyond aggregate gender balance. The study relies on automated demographic classifiers, which may misinterpret culturally diverse or ambiguous appearances. Furthermore, variations in face-detection coverage across models may limit the representativeness of the estimated gender distributions. Future research should examine multilingual prompts and broader demographic categories.


\section*{Declarations}

\textbf{Conflict of interest}
The authors declare that they have no known competing financial interests or personal relationships that could have appeared to influence the work reported in this paper.

\bibliography{sn-bibliography}

\end{document}